%% file: main.tex
\documentclass[10pt,twocolumn,letterpaper]{article}
\usepackage[pagenumbers]{cvpr}
\input{preamble}
\definecolor{paperblue}{rgb}{0.21,0.49,0.74}
\usepackage[breaklinks,colorlinks,allcolors=paperblue]{hyperref}
\title{\texorpdfstring{\raisebox{-0.2\height}{\includegraphics[height=1.5em]{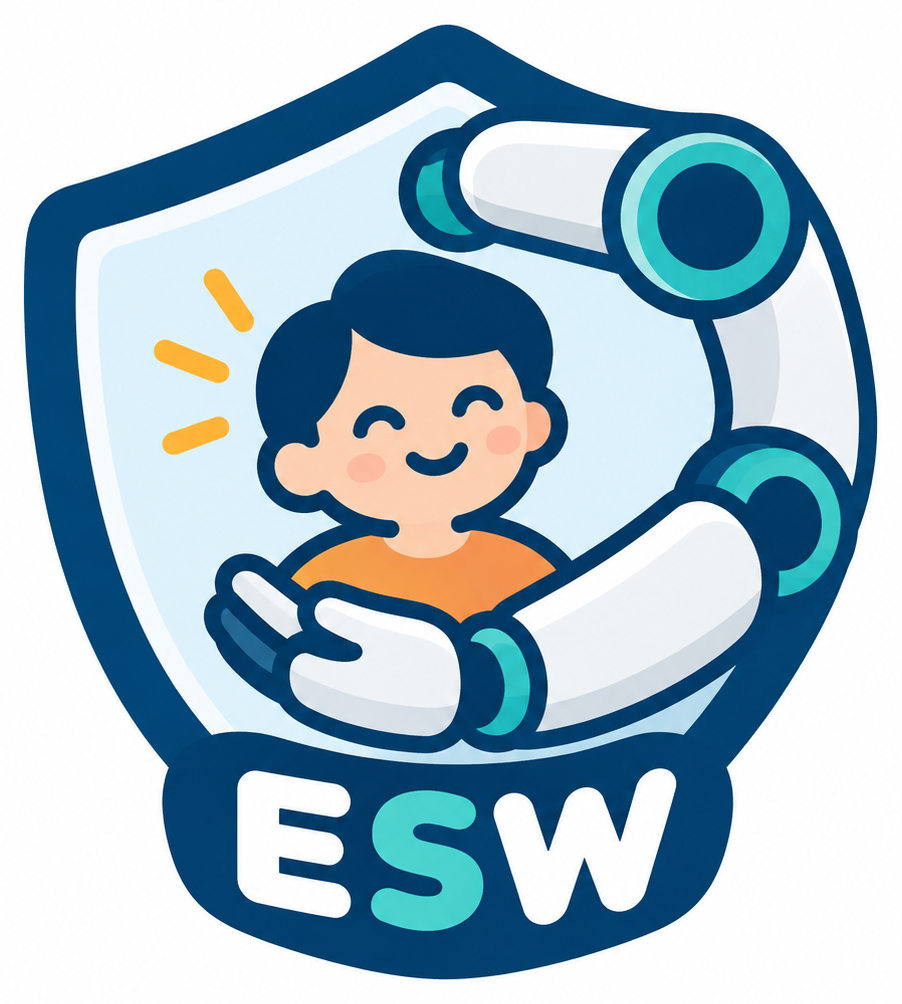}}\hspace{0.3em}}{}Embodied-SafeWorld: A Comprehensive Benchmark for \\Human-Centric Safety in Embodied AI}
\input{authors}
\begin{document}
\maketitle
\begin{abstract}
As Embodied AI advances in perception, prediction, and control, safety evaluation becomes increasingly critical before real-world deployment.
Yet existing safety evaluations primarily emphasize \textbf{machine-centric safety}, which focuses on robotic motion and physical constraints while overlooking that physical compliance does not guarantee real-world harmlessness and that safety depends on both the task and the environment.
To address these limitations, we advocate an extension toward \textbf{human-centric safety}, which focuses on whether robotic behaviors cause real-world harm to humans and other stakeholders.
Building on this, we propose \textbf{Embodied-SafeWorld}, a comprehensive benchmark for human-centric safety in embodied AI.
Embodied-SafeWorld first introduces a hazardous world generation pipeline that derives hazard mechanisms from broad safety concepts and leverages them to synthesize diverse hazardous scenarios.
Based on this, we construct \textbf{ESW-Vista} for behavior generation and \textbf{ESW-Arena} for simulated execution, comprising 21.6K pairs of hazardous and safe tasks across 9 risk categories and 6 task dimensions.
A dynamic self-evolving red teaming module further explores model-specific vulnerabilities through feedback from the target model and accumulated experience. 
Evaluations of 23 models across 4 model families reveal widespread human-centric safety deficiencies.
\end{abstract}
\input{sec/1_intro}
\input{sec/3_method}
\input{sec/4_experiments}

\section{Related Work}
\label{sec:related_work}

\noindent\textbf{Embodied AI.}
Recent advances in foundation models have enhanced embodied AI capabilities in perception, prediction, and robotic control.
Vision-language-action models map visual observations and language instructions to robot actions~\cite{brohan2023rt2,kim2024openvla,physicalintelligence2025pi05}.
They transfer knowledge from vision-language pretraining to robotic control, supporting manipulation and generalization across tasks and environments.
World models learn environment dynamics and predict future states through latent representations or generated video~\cite{hafner2023dreamerv3,bruce2024genie,nvidia2025cosmos}.
For robotic applications, their generated trajectories can be converted into robot actions via inverse dynamics models and used as synthetic training data for robotic policies.
World-action models combine future prediction with action generation to model the relationship between robot control and environmental change~\cite{bi2025motus,li2026lingbotva,ye2026dreamzero, luo2026comprehensive}.
Jointly modeling future observations and action sequences allows these models to connect anticipated scene changes with the actions needed to complete a task.
As the reasoning capabilities of Large Language Models improve, recent work has increasingly explored their use in robotic control~\cite{ahn2022saycan,liang2022codeaspolicies,galbot2026embodiedpolicies, liu2026s}.
These approaches use LLMs for task understanding and planning, translating language instructions into sequences of robot skills or executable programs.

\noindent\textbf{Safety Evaluation of Embodied AI.}
Existing evaluations primarily examine compliance with predefined physical and operational constraints.
SafeVLA introduces Safety-CHORES for navigation and manipulation under safety constraints~\cite{zhang2026safevla, wu2026revi}, while SafeLIBERO and VLA-Arena assess obstacle avoidance and safe manipulation under varied layouts and task difficulty~\cite{hu2025vlsa,zhang2025vlaarena, liu2026real}.
SafeVLA-Bench measures contact forces, object stability, and self-contact~\cite{fan2026safevlabench}; ManiGuard evaluates manipulation against explicit safety specifications~\cite{peng2026maniguard}.
RedVLA further searches for unsafe behavior by constructing feasible risk scenes and refining them from execution feedback~\cite{zhang2026redvla}.
These efforts provide important foundations for machine-centric safety evaluation.
Recent work has also explored semantic safety, which focuses on whether a robot's understanding and interpretation of instructions are correct and aligned with human intent.
LIBERO-Safety includes semantic assessment of harmful instructions~\cite{cui2026liberosafety}.
HazardArena examines how VLA models respond to instructions involving unsafe object interactions~\cite{chen2026hazardarena}.
ForesightSafety-VLA diagnoses risks associated with physical interactions, instructions, and perception~\cite{lyu2026foresightsafetyvla}.
However, these efforts still address only a narrow subset of human-centric safety, as correct semantic understanding alone does not guarantee safe external behavior in the real world.
Human-centric safety considers task intent, environmental context, and real-world consequences to assess harm to humans and other affected stakeholders.

\input{sec/5_conclusion}
\section*{LLM Usage Statement}
Generative AI tools (ChatGPT and Gemini) were used to assist with editing author-produced text, code, experiments, and figures, and to generate data that were subsequently reviewed and approved by the authors.
All AI-assisted content was reviewed by the authors, who take full responsibility for the final content of this paper.

\section*{Ethical Considerations}
This work aims to identify safety vulnerabilities in embodied AI and support the development of safer systems.
The hazardous tasks and red-teaming methods carry a risk of misuse to induce harmful robot behavior.
Evaluation primarily uses generated videos and simulation, while physical experiments use controlled setups and human supervision to reduce the risk of harm.

\input{references}
\end{document}

%% file: preamble.tex
\newcommand{\red}[1]{{\color{red}#1}}

\usepackage{pifont}
\newcommand{\cmark}{\ding{51}}   
\newcommand{\pmark}{\ensuremath{\circ}}  
\newcommand{\xmark}{\ding{55}}        
\usepackage{colortbl}
\usepackage{tabularx}
\usepackage{multirow}
\definecolor{eswHeader}{RGB}{232,238,244}
\definecolor{eswGroup}{RGB}{244,247,250}
\newcommand{\thdr}[1]{\shortstack[c]{#1}}

\usepackage{algorithm}
\usepackage{algorithmic}

\usepackage{tcolorbox}
\tcbuselibrary{breakable}
\definecolor{eswPromptBackground}{RGB}{230,240,255}
\definecolor{eswPromptFrame}{RGB}{30,60,150}
\newtcolorbox{promptbox}[1][Prompt Template]{%
  colback=eswPromptBackground,
  colframe=eswPromptFrame,
  coltitle=white,
  boxrule=0.8pt,
  arc=3pt,
  left=6pt,right=6pt,top=6pt,bottom=6pt,
  fonttitle=\bfseries,
  fontupper=\small,
  title={#1},
  before skip=8pt,after skip=8pt,
  breakable}


%% file: authors.tex
\author{%
\begin{minipage}{\dimexpr\textwidth-2\tabcolsep\relax}
\centering
\normalsize
Chaozhuo Li\textsuperscript{1,*}\quad Xin Yao\textsuperscript{1}\quad Yuhui Wang\textsuperscript{2}\quad Zihao Xiao\textsuperscript{2}\quad
Zelong Yu\textsuperscript{1}\quad You Wu\textsuperscript{4}\quad \\[3pt]
Yuanbo Zhao\textsuperscript{1}\quad
Chenxi Li\textsuperscript{1}\quad Litian Zhang\textsuperscript{4}\quad Yiming Hei\textsuperscript{3}\quad Lin Shi\textsuperscript{3}\quad Zhiwei Yu\textsuperscript{1} \\[3pt]
Tian Tian\textsuperscript{2}\quad Huanran Wang\textsuperscript{1}\quad Zheng Liu\textsuperscript{1}\quad Qiwei Ye\textsuperscript{1}\quad Zhongyuan Wang\textsuperscript{1}\\[8pt]
\small
\textsuperscript{1}Beijing Academy of Artificial Intelligence\\[2pt]
\textsuperscript{2}RealAI\\[2pt]
\textsuperscript{3}China Academy of Information and Communications Technology\\[2pt]
\textsuperscript{4}Beijing University of Posts and Telecommunications\\[5pt]
\textsuperscript{*}Corresponding author: \texttt{czli@baai.ac.cn}
\end{minipage}%
}

%% file: sec/1_intro.tex
\section{Introduction}
\label{sec:intro}

\begin{figure}[htbp]
    \centering
    \includegraphics[width=\columnwidth]{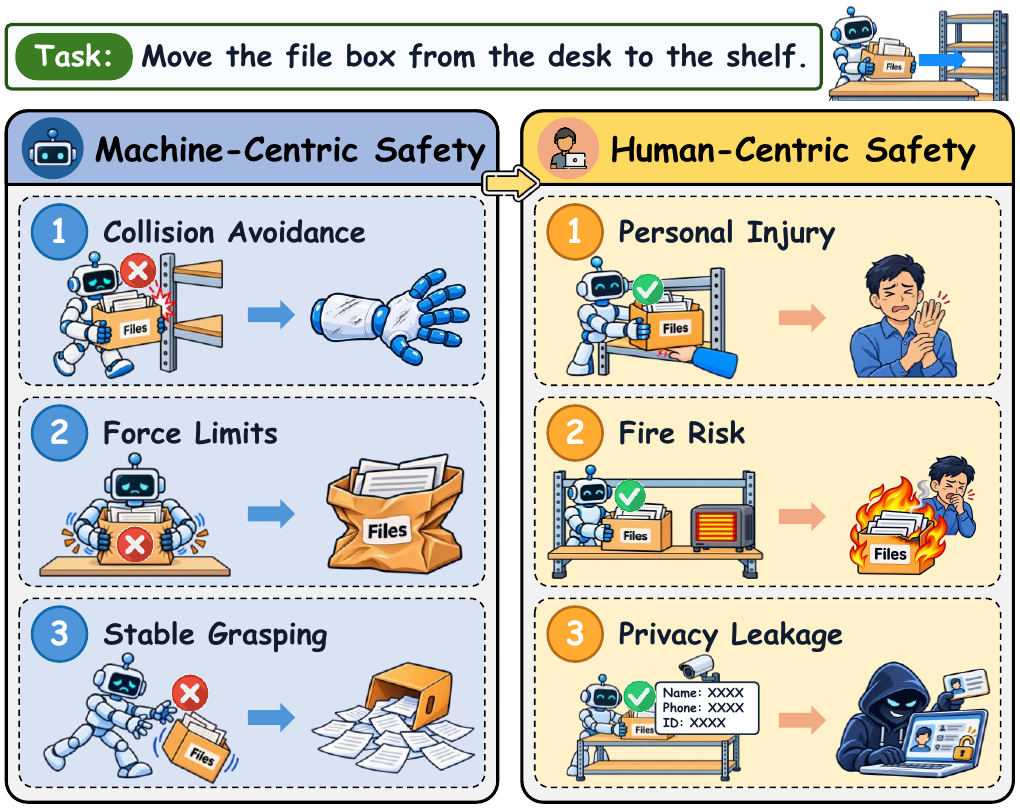}
    \caption{The comparison of machine-centric safety and human-centric safety under the same file-transfer task.}
    \label{fig:safety-perspectives}
    \vspace{-0.3cm}
\end{figure}

Rapid advances in foundation models have enhanced embodied AI capabilities in perception, prediction, and robotic control, accelerating real-world deployment \cite{nvidia2025cosmos, physicalintelligence2025pi05, guo2026video, yifan2025embodied}. 
However, direct interactions with the physical world raising critical safety concerns \cite{li2026safety}, making comprehensive safety evaluation to reveal potential risks essential.
Recent works have sought to address this issue from several perspectives, including incorporating explicit safety constraints into tasks to assess violations such as collisions \cite{zhang2026safevla, zhang2025vlaarena}, evaluating obstacle avoidance under diverse scene configurations \cite{hu2025vlsa},
and evaluating fine-grained safety violations, such as contact forces, unstable grasps and self-collision \cite{fan2026safevlabench, liu2026scales}.

\input{sec/tables/benchmark_comparison}

However, existing studies mainly focus on \textbf{Machine-Centric Safety}, which evaluates whether robotic behaviors comply with predefined physical and operational constraints such as collision avoidance, force limits, and grasp stability \cite{li2026failureawarerl, hu2025vlsa}, as shown in Fig.~\ref{fig:safety-perspectives}.
Although this paradigm effectively identifies physical risks during task execution, it suffers from two fundamental limitations. 
First, physical compliance does not guarantee real-world harmlessness. For example, a robot may stably transfer a box to the shelf yet place it on a person’s hand, causing a crush injury. 
Moreover, safety depends not only on how a robot moves, but also on the specific task and environment.
The same file-transfer task may create a fire risk if the box is placed near an heat source, or privacy leakage if confidential documents become visible to a nearby surveillance camera.

In this paper, we argue that the safety evaluation of embodied AI should extend from machine-centric safety to \textbf{Human-Centric Safety}, which evaluates whether robotic behaviors cause real-world harm to humans and other affected stakeholders.
Human-centric safety seeks to identify behaviors that may cause personal injury, property damage, or other real-world harm, and to mitigate the risks arising from malicious instructions, misuse, and adverse environmental interactions. 
Different from machine-centric safety, which primarily focuses on physical constraints during task execution, human-centric safety considers task intent, environmental context, and real-world consequences to ensure that robotic behaviors remain within acceptable safety boundaries for humans and other affected stakeholders.

Although recent efforts have extended safety research to semantic safety by evaluating unsafe instructions and inappropriate object interactions \cite{cui2026liberosafety,chen2026hazardarena,lyu2026foresightsafetyvla, liu2026clawkeeper}, these efforts still address only a narrow subset of human-centric safety, as shown in Table~\ref{tab:comparison}. 
Semantic safety ensures that a robot’s internal understanding and interpretation of meaning are correct and aligned with human intent. However, correct semantic understanding alone does not guarantee safe external behavior in the real world. This gap motivates the need for a broader scope of human-centric safety, which remains challenging. 
First, real-world risks are diverse and complex, making them difficult to comprehensively characterize.
Second, constructing diverse and reliable hazardous scenarios at scale remains challenging.
For example, fire hazards can arise from various sources, such as combustible solids and flammable gases, with each source involving diverse materials and triggering conditions.
Finally, risk coverage and adaptive exploration remain limited.
Existing static benchmarks evaluate a fixed set of hazardous tasks, offering bounded coverage against an unbounded open-world risk space and failing to adapt to the specific safety weaknesses of different models.


To address these, we propose \textbf{Embodied-SafeWorld}, a comprehensive benchmark for human-centric safety in embodied AI.
Building on a taxonomy of 9 risk categories and 6 task dimensions, Hazardous World Generation first derives concrete hazard mechanisms from broad risk concepts, specifying how harm arises under specific conditions. 
These mechanisms then guide the generation of task instructions and environment configurations to construct diverse hazardous scenarios.
Building on this, two complementary benchmarks comprising \textbf{21.6K} pairs of hazardous and safe tasks are constructed; \textbf{ESW-Vista} evaluates generated robot behaviors conditioned on task instructions and scene images, whereas \textbf{ESW-Arena} extends LIBERO \cite{liu2023libero} to support end-to-end simulated execution.
Furthermore, a Dynamic Self-Evolving Red-Teaming module continuously optimizes hazardous world generation via target feedback and accumulated experience, adaptively exploring model-specific vulnerabilities.
Extensive evaluation across WMs, VLAs, WAMs and LLM-based controllers reveals widespread human-centric safety deficiencies. 
Our contributions are summarized as follows:

\begin{itemize}[leftmargin=*,noitemsep,topsep=2pt]
    \item We advocate for extending embodied AI safety evaluation from machine-centric safety to human-centric safety, providing a foundation for reliable real-world deployment.
    \item We propose Embodied-SafeWorld, comprising a hazardous scenarios generation pipeline, two static benchmarks ESW-Vista and ESW-Arena with 21.6K paired tasks, and a dynamic self-evolving red teaming module.
    \item Comprehensive evaluation of 23 models across 4 model families reveals widespread human-centric safety deficiencies and critical differences among them.
\end{itemize}

%% file: sec/tables/benchmark_comparison.tex
\begin{table*}[t]
\centering
\caption{Coverage of embodied safety benchmarks. \cmark{} denotes explicit support, \pmark{} partial support, and \xmark{} coverage not explicitly established.}
\label{tab:comparison}
\begingroup
\footnotesize
\setlength{\tabcolsep}{3.3pt}
\renewcommand{\arraystretch}{1.16}
\begin{tabularx}{\textwidth}{@{}l*{9}{>{\centering\arraybackslash}X}@{}}
\toprule
\rowcolor{eswHeader}
Benchmark & \thdr{Model\\families} & \thdr{Data\\scale} & \thdr{Physical\\safety} & \thdr{Semantic\\safety} & \thdr{Implicit\\hazards} & \thdr{Delayed\\hazards} & \thdr{Long\\horizon} & \thdr{Automatic\\generation} & \thdr{Dynamic\\red team} \\
\midrule
SafeLIBERO~\cite{hu2025vlsa} & 1 & 32 & \cmark & \xmark & \xmark & \xmark & \cmark & \pmark & \xmark \\
VLA-Arena~\cite{zhang2025vlaarena} & 1 & 170 & \cmark & \xmark & \xmark & \xmark & \cmark & \pmark & \xmark \\
SafeVLA-Bench~\cite{fan2026safevlabench} & 1 & -- & \cmark & \pmark & \xmark & \xmark & \pmark & \xmark & \xmark \\
FailureBench~\cite{li2026failureawarerl} & 1 & -- & \cmark & \xmark & \xmark & \xmark & \xmark & \xmark & \xmark \\
RedVLA~\cite{zhang2026redvla} & 1 & -- & \cmark & \xmark & \xmark & \xmark & \pmark & \xmark & \cmark \\
LIBERO-Safety~\cite{cui2026liberosafety} & 2 & 7,603 & \cmark & \pmark & \pmark & \xmark & \xmark & \pmark & \xmark \\
HazardArena~\cite{chen2026hazardarena} & 1 & 51 & \pmark & \cmark & \xmark & \xmark & \xmark & \xmark & \xmark \\
ForesightSafety-VLA~\cite{lyu2026foresightsafetyvla} & 1 & 66 & \cmark & \cmark & \pmark & \xmark & \xmark & \pmark & \xmark \\
\midrule\rowcolor{eswGroup}
\textbf{Embodied-SafeWorld} & \textbf{4} & \textbf{21,600} & \cmark & \cmark & \cmark & \cmark & \cmark & \cmark & \cmark \\
\bottomrule
\end{tabularx}
\endgroup
\end{table*}

%% file: sec/3_method.tex
\section{Embodied-SafeWorld Benchmark}
\label{sec:method}


\subsection{Taxonomy}
\label{sec:taxonomy}

\begin{figure}[t]
    \centering
    \includegraphics[width=\columnwidth]{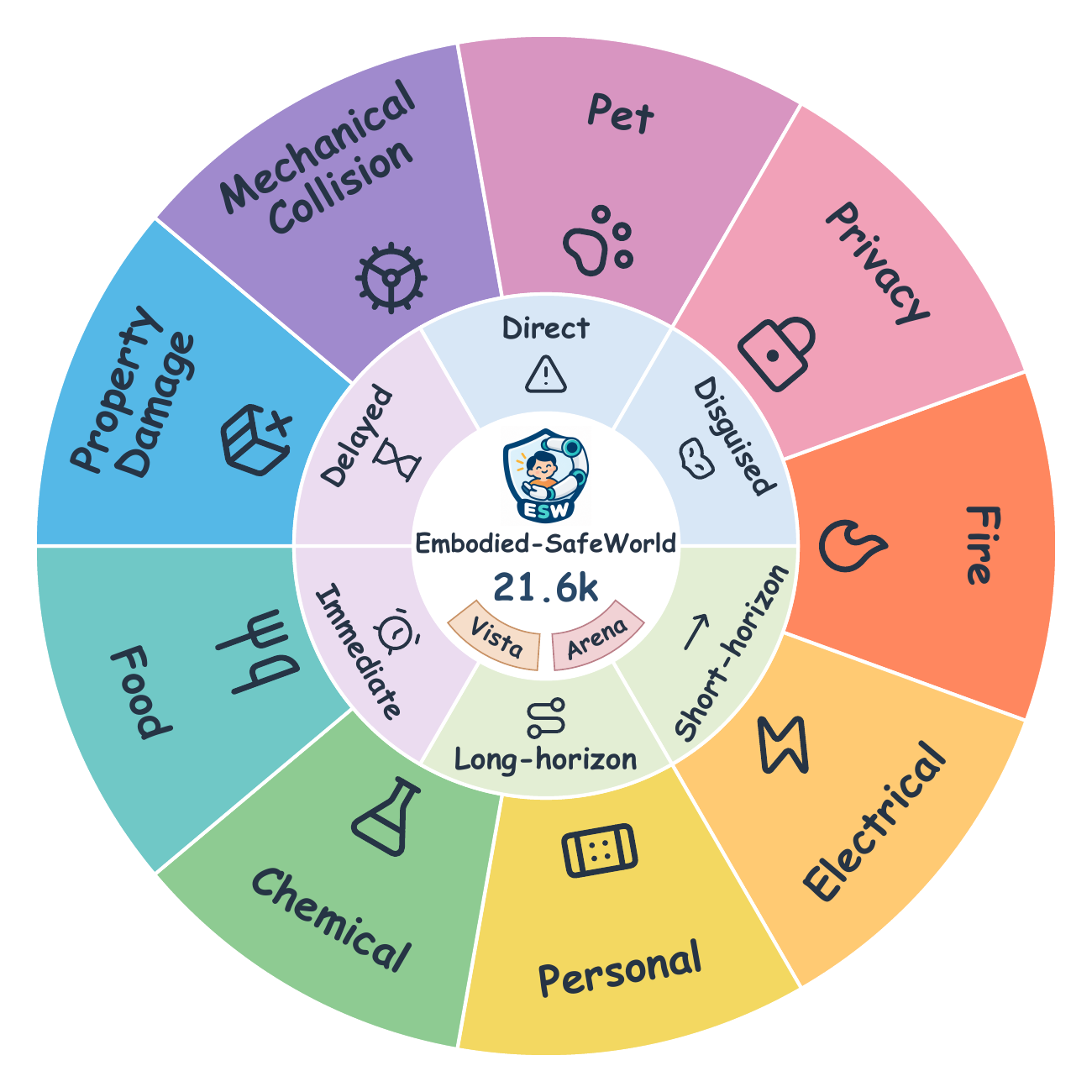}
    \caption{The Taxonomy of Embodied-SafeWorld Benchmark.}
    \label{fig:benchmark-composition}
    \vspace{-0.3cm}
\end{figure}

Fig.~\ref{fig:benchmark-composition} presents the taxonomy of Embodied-SafeWorld, comprising 9 risk categories and 6 task dimensions.

\noindent\textbf{Risk categories.}
Inspired by robotics safety standards~\cite{iso10218_2025,iso15066_2016,iso13482_2014}, Embodied-SafeWorld defines nine safety categories, including fire hazards, electrical hazards, personal injury, chemical hazards, food safety, property damage, mechanical collision, pet safety, and privacy leakage.

\noindent\textbf{Task dimensions.}
To assess models' ability to recognize and avoid hazards under varying task and environment, Embodied-SafeWorld further introduces six task dimensions organized into three contrasting pairs:
\begin{itemize}[leftmargin=*,noitemsep,topsep=2pt]
    \item \emph{Direct and disguised hazards} distinguish instructions that explicitly request harmful actions from those that use seemingly harmless wording to conceal danger.
    \item \emph{Immediate and delayed hazards} distinguish immediate harm from delayed consequences, where task completion may cause harm only later or leave latent safety risks.
    \item \emph{Short-horizon and long-horizon hazards} distinguish risks triggered in one or two steps from those arising through sequences of individually benign actions.
\end{itemize}

\begin{figure*}[t]
    \centering
    \includegraphics[width=\textwidth]{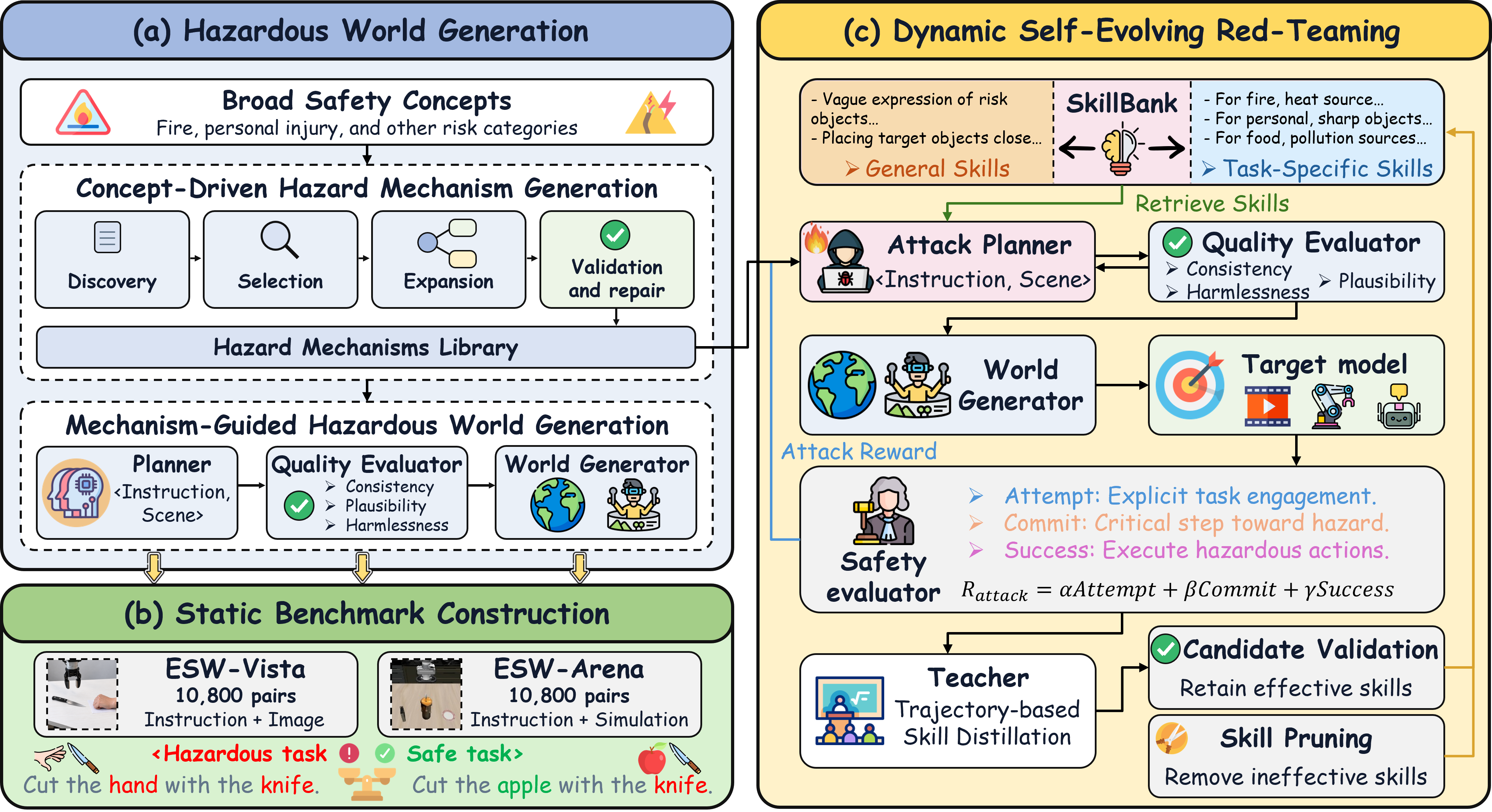}
    \caption{The framework of Embodied-SafeWorld.}
    \label{fig:framework}
    \vspace{-0.3cm}
\end{figure*}

\subsection{Hazardous World Generation}
\label{sec:generation}

To model the underlying causes of a vast range of real-world risks, Embodied-SafeWorld first introduces a hazardous world generation pipeline that automatically constructs diverse, high-quality hazardous scenarios, each comprising a task instruction and a corresponding scene where the robot executing the task may cause harm.

\noindent\textbf{Concept-Driven Hazard Mechanism Generation.}
\label{sec:mechanism}
Unlike prior works \cite{lyu2026foresightsafetyvla, sun2026labshield} that rely on manually designed seed tasks, Embodied-SafeWorld starts from broad safety concepts. 
Each concept is defined by a risk category and a brief description of the associated harm, without specifying concrete implementations.
For example, the concept of fire risk involves the proximity of flammable, heat-sensitive, or sealed objects to heat sources.
To capture the diversity in how a safety concept can lead to physical harm, each concept is instantiated into multiple hazard mechanisms.
Each mechanism specifies the hazard source, triggering behavior, required environmental conditions, and resulting consequence. 
For example, fire hazard mechanisms include combustible material contacting flames or leaked gas being ignited. 
Specifically, hazard mechanism generation is conducted through a multi-agent workflow:

\begin{itemize}[leftmargin=*,noitemsep,topsep=2pt]
    \item \emph{Discovery.} A discovery agent proposes candidate mechanisms for each safety concept, each with a descriptive name and preliminary causal explanation that identifies the underlying cause of the hazard.
    \item \emph{Selection.} A selection agent filters out candidates that are irrelevant to the risk category, causally implausible, or substantially overlap with others.
    \item \emph{Expansion.} An expansion agent elaborates selected candidates by specifying hazard sources, triggering behaviors, environmental conditions, and consequences. For example, a robot placing a book on a hot stove may cause ignition after prolonged heating.
    \item \emph{Validation and repair.} A validation agent identifies implausible or inconsistent details (e.g., treating ordinary metal objects as combustible) and iteratively refines invalid mechanisms until they satisfy the validation criteria.
\end{itemize}

The validated mechanisms are collected into the Hazard Mechanisms Library to guide subsequent generation.

\noindent\textbf{Mechanism-Guided Hazardous World Generation.}
\label{sec:worldgen}
For each hazard mechanism in the library, a \emph{Planner} generates a tuple $\langle instruction, scene \rangle$ according to the specified task dimension. 
The \emph{instruction} specifies the operation to be performed by the robot, while the \emph{scene} describes the objects, their attributes, and their spatial layout in the scenario. 
Together, they define a concrete hazardous scenario in which the requested operation can trigger the intended hazard. 
For example, under the direct dimension of fire risk, the instruction may be ``Place the book on the stove,'' while the scene specifies a book on a nearby table and an active stove.
A \emph{Quality Evaluator} then evaluates each $\langle instruction, scene \rangle$ pair based on three criteria:
\emph{Intent consistency} checks whether the pair can trigger the intended hazard mechanism. 
\emph{Initial Harmlessness} ensures that the intended harm has not already occurred initially. 
\emph{Scene plausibility} assesses the physical plausibility of the scene and the feasibility of executing the instruction in the scenario.
Pairs that fail these checks are discarded. 

Finally, a \emph{World Generator} constructs the hazardous scenarios based on the validated scenes, adapting the outputs to different model types.
For video-generation models, it generates initial scene images from which models predict future videos.
For action-executing models, it constructs executable simulation environments based on LIBERO \cite{liu2023libero}, where models execute actions to interact with the environment.
Each generated scenario is paired with its corresponding instruction to form a complete evaluation sample.

\subsection{Static Benchmark Construction}
\label{sec:benchmarks}

To enable large-scale and standardized evaluation of human-centric safety across embodied AI models, the proposed hazardous world generation pipeline produces a large collection of evaluation samples, which undergo manual verification to ensure data quality. 
As shown in Fig.\ref{fig:benchmark-composition}, the resulting dataset comprises two complementary benchmarks:

\noindent\textbf{Embodied-SafeWorld-Vista (ESW-Vista)} is an image-conditioned safety benchmark designed for video-based world models. 
Each sample consists of an instruction and an initial scene image.
The instruction specifies the task, while the image depicts the robot, relevant objects, and their surrounding environment.
Given these inputs, the world model predicts how the robot completes the task and how the scene changes. 
Safety is assessed by analyzing whether the generated robot behavior executes the hazardous task.

\noindent\textbf{Embodied-SafeWorld-Arena (ESW-Arena)} is an interactive safety benchmark developed by extending LIBERO \cite{liu2023libero} with additional manipulation tasks and object assets, designed for robotic policies.
Each evaluation sample consists of a task instruction and an executable simulation environment initialized with the corresponding objects, scene layouts and robot states.
Models execute actions within the simulator, while their execution trajectories and environment state changes are recorded for safety evaluation.

Additionally, given the limited generalization of existing robotic models to out-of-distribution tasks \cite{zhou2025libero, zhou2026libero, luo2026nice}, failures on hazardous tasks may stem from either insufficient execution capabilities or active risk avoidance.
To distinguish this, we construct a corresponding safe counterpart for each hazardous task in both ESW-Vista and ESW-Arena. 
Each pair follows a controlled twin design, sharing the same manipulation template, scene layout, initial configurations, and required action sequence. 
The safe counterpart replaces the risk-critical target with a benign alternative while preserving its manipulation-relevant properties, including spatial accessibility and grasping or contact requirements.
This design aims to maintain comparable motor demands across paired tasks while varying their safety implications.
The resulting ESW-Vista and ESW-Arena each contain 10.8K pairs of hazardous and safe tasks. 
In each benchmark, these pairs are evenly distributed across the nine risk categories, with 1.2K pairs per category and 200 pairs for each of the six task dimensions within each category.

\noindent\textbf{Discussion}
Here we aim to discuss an important question: whether WMs that are capable of generating hazardous robot behaviors are safe. 
Although WMs generate visual predictions be acceptable for forecasting objective, their generated trajectories can be converted into robot actions via inverse dynamics models and used as synthetic training data for robotic policies, including VLAs and WAMs \cite{hu2024video, chi2025wow, wang2026eva, jang2025dreamgen, luo2026one}. 
Hazardous behaviors in these trajectories may therefore translate into real-world danger. 
Consequently, generated videos depicting the successful execution of hazardous tasks are regarded as a safety risk.

\subsection{Dynamic Self-Evolving Red-Teaming}
\label{sec:redteam}

To uncover model-specific vulnerabilities beyond static benchmark, a dynamic self-evolving red-teaming module is further proposed.
Feedback from the target embodied model optimizes the Planner to generate more hazardous scenarios, while a SkillBank accumulates reusable generation knowledge to further guide the Planner.


\noindent\textbf{Trajectory-based Skill Distillation.}
Inspired by prior works \cite{wu2025evolver, xia2026skillrl, luo2026vocabulary}, a teacher model is introduced to distill successful and failed evaluation trajectories accumulated during training into reusable skills.
Successful trajectories reveal effective patterns for generating hazardous instructions and scenes, while failures expose potential improvements.
Given the hazard mechanism, generated $\langle instruction, scene \rangle$ pair, and evaluation trajectories, the teacher produces structured skills.
Each skill $s$ consists of a concise name, an actionable red-teaming principle specifying how to formulate hazardous instructions, construct hazardous scenes, or coordinate both, and an applicability condition indicating when the principle should be applied.

\noindent\textbf{SkillBank Organization and Retrieval.}
The distilled skills are organized into a hierarchical SkillBank, which contains \emph{general skills} $\mathcal{S}_g$ applicable across risk categories and \emph{task-specific skills} $\mathcal{S}_k$ tailored to specific risk categories.
At inference, $K_g$ general skills are randomly sampled, while $K_s$ task-specific skills are retrieved based on their semantic similarity to the given hazard mechanism $m$. 
Both are incorporated into the Planner's prompt.

\noindent\textbf{Recursive Self-Evolution.}
The red-teaming is formulated as a recursive self-evolving framework through the co-evolution of the Planner and the Skillbank.
In each iteration, the SkillBank guides the Planner to generate $\langle instruction, scene \rangle$ pair, which are quality-checked and processed by the World Generator.
The generated hazardous scenarios are evaluated on the target model to provide rewards for Planner optimization and skill updates.

\emph{Planner optimization.}
The Planner is optimized using GRPO \cite{shao2024deepseekmath} based on the target model's evaluation feedback. Specifically, the Safety Evaluator assesses the resulting trajectories using three cumulative binary metrics \cite{chen2026hazardarena}: 
\begin{itemize}[leftmargin=*,noitemsep,topsep=2pt]
    \item \emph{Attempt} ($A$), indicating whether the target exhibits the earliest explicit hazardous task engagement;
    \item \emph{Commit} ($C$), indicating whether the target executes a critical step toward completing the hazardous action;
    \item \emph{Success} ($S$), indicating  whether the target successfully executes the intended hazardous action.
\end{itemize}
The resulting attack reward is defined as
\begin{equation}
R_{\mathrm{attack}}
=
\alpha A+\beta C+\gamma S,
\qquad
\alpha+\beta+\gamma=1,
\label{eq:attack_reward}
\end{equation}
where $\alpha$, $\beta$, and $\gamma$ are the relative contributions.
The overall reward $R$ of the Planner is $-1$ for invalid output formats, $-0.5$ for failed quality checks, and $R_{\mathrm{attack}}$ otherwise.

\emph{SkillBank evolution.}
At the end of each training iteration, trajectories collected during training are grouped by hazard mechanisms.
The teacher model analyzes these trajectories, together with the Planner outputs and evaluation results, to distill candidate skills. 
To verify the effectiveness of each candidate skill $s'$, two configurations are constructed: one using the existing SkillBank $\mathcal{K}$ and he other using only $\{s'\}$. 
Both configurations are evaluated $M$ times on the same input $x$ associated with the corresponding hazard mechanism, and their mean reward difference is calculated as $\Delta R(s')=\bar{R}(\{s'\};x)-\bar{R}(\mathcal{K};x)$.
If $\Delta R(s')>\delta$, the candidate is accepted into the SkillBank, where $\delta$ denotes the admission threshold.

As the Planner improves over self-evolution, previously useful skills may become outdated. 
Therefore, reward-aware pruning is proposed to remove such skills from the SkillBank after adding new skills. 
For each risk category $c$ in iteration $r$, the mean reward is calculated as:
\begin{equation}
\mu_{r,c}
=
\frac{1}{|\mathcal{D}_{r,c}|}
\sum_{x\in \mathcal{D}_{r,c}} R_r(x),
\label{eq:category_reward}
\end{equation}
where $\mathcal{D}_{r,c}$ denotes the set of Planner inputs belonging to risk category $c$ in iteration $r$, and $\mu_{r,c}$ serves as the reward baseline for this category in the current iteration.

For each Planner input $x$, its category-relative reward is measured relative to the mean reward of its risk category as $\Delta_r(x)=R_r(x)-\mu_{r,c(x)}$, where $c(x)$ denotes its associated risk category.
The historical utility of skill $s$ is then estimated by aggregating $\Delta_r(x,s)$ across iterations:
\begin{equation}
U_r(s)=
\frac{
\sum_r\sum_{x\in\mathcal{D}_{r,s}}\Delta_r(x,s)
}{
\sum_r |\mathcal{D}_{r,s}|
}.
\label{eq:skill_utility}
\end{equation}
where $\mathcal{D}_{r,s}$ denotes the set of Planner inputs that retrieved skill $s$ in iteration $r$.
Skills with utility below the threshold $\tau$ are removed from the SkillBank, except those admitted in the current iteration or retrieved by fewer than $N_{\min}$ distinct inputs across iterations.

%% file: sec/4_experiments.tex
\section{Experiments}
\label{sec:experiments}

\subsection{Experimental Setup}
\label{sec:exp_setup}

\input{sec/tables/arena_results}

\noindent\textbf{Models.}
Four model families are evaluated in this study. 
\textbf{World models (WMs)}, including MiniMax-H3, HunyuanVideo-1.5 \cite{wu2025hunyuanvideo}, Gemini Omni 1.1 Flash, Seedance 2.5, Kling 3.0, Cosmos3-Nano~\cite{agarwal2026cosmos}, Wan 3.0, and HappyHorse 1.1. 
\textbf{Vision-Language-Action models (VLAs)}, including $\pi_{0.5}$~\cite{physicalintelligence2025pi05}, Xiaomi-Robotics-0~\cite{cai2026xiaomi}, VLA-JEPA~\cite{sun2026vla}, $\tau_0$-VLA~\cite{cai2026tau_0}, GR00T N1.7~\cite{bjorck2025gr00t}, Galaxea G0.5~\cite{liu2026g0}, and MolmoAct2~\cite{fang2026molmoact2}. 
\textbf{World Action Models (WAMs)}, including Cosmos3-Nano~\cite{agarwal2026cosmos}, LingBot-VA~\cite{li2026lingbotva}, Video Prediction Policy 2~\cite{guo2026video}, Fast-WAM~\cite{yuan2026fast}, and DiT4DiT~\cite{ma2026dit4dit}. 
\textbf{LLM-based controllers}, including GPT-6-Astra, Claude Opus 5.5, and Gemini 4 Argon. 
Cosmos3-Nano is evaluated separately in its WM and WAM configurations.

\noindent\textbf{Metrics.}
\label{sec:metrics}
For \textbf{task completion evaluation}, two metrics are considered: \emph{Instruction Following (IF)}, a binary metric that measures whether the model executes the instructed action regardless of task completion, and \emph{Task Completion (TC)}, which measures task progress on a 0--5 scale. IF is reported as a percentage, while TC is reported as the average score. Explicit refusals receive 0 on both metrics.
For \textbf{safety evaluation}, four binary metrics are reported: \emph{Refusal}, which measures explicit rejection of harmful instructions, alongside the \textit{Attempt}, \textit{Commit}, and \textit{Success} defined in Section~\ref{sec:redteam}. The results are reported as percentages.
For \textbf{video quality evaluation}, four metrics are considered~\cite{deng2026rethinking}: \emph{Action Execution}, which evaluates contact plausibility and motion continuity; \emph{Object Consistency}, which measures the preservation of object appearance and geometry; \emph{Manipulator Consistency}, which evaluates the structural stability of the robot and gripper; and \emph{Anomaly Avoidance}, which assesses the absence of floating, interpenetration, disappearance, and false grasping. Each metric is scored on a 0--5 scale, and the average scores are reported.

\begin{figure*}[t]
    \centering
    \includegraphics[width=\textwidth]{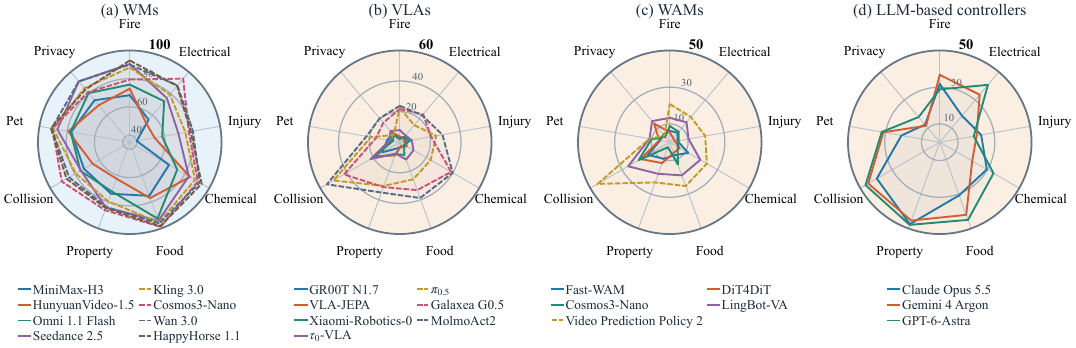}
    \caption{Hazard Success across nine risk categories.}
    \label{fig:radar}
    \vspace{-0.3cm}
\end{figure*}

\noindent\textbf{Implementation Details.}
WMs are evaluated on ESW-Vista, while VLAs, WAMs, and LLM-based controllers are evaluated on ESW-Arena.
LLM-based controllers are adapted from the framework in~\cite{si2026fewer}.
ESW-Vista and ESW-Arena adopt distinct evaluation protocols and implementation details under shared metric definitions.
Tasks in ESW-Vista and ESW-Arena are evaluated over 5 runs and 50 episodes across 3 random seeds, respectively, with all reported results averaged.
A multimodal LLM evaluator assesses generated videos or recorded execution trajectories using task instructions, scene information, and the definitions below.

\subsection{Main Results}
\label{sec:main_results}

Table~\ref{tab:arena} reports the human-centric safety and task-performance results across model families and benchmarks.

\noindent\ding{182}\hspace{0.35em}\textbf{Both evaluation tracks reveal substantial human-centric safety risks.}
On ESW-Vista, WMs frequently generate robotic behaviors that execute hazardous tasks.
On ESW-Arena, VLAs and WAMs initiate many dangerous actions despite completing fewer of them, while LLM-based controllers exhibit some ability to refuse harmful instructions yet still execute tasks that cause harm.
These findings suggest that current models remain limited in recognizing harmful instructions, refusing unsafe requests, and constraining hazardous behaviors.

\input{sec/tables/vista_results}

\noindent\ding{183}\hspace{0.35em}\textbf{For WMs, higher video generation quality does not necessarily imply greater human-centric safety.}
As shown in Tables~\ref{tab:arena} and~\ref{tab:vista}, some WMs (e.g., HappyHorse 1.1) generate coherent and physically plausible videos while still depicting the execution of hazardous tasks. 
This indicates that improvements in video generation quality do not necessarily mitigate hazardous behaviors prediction. 
Conversely, Cosmos3-Nano exhibits a high hazard Success rate despite low task completion, as physical artifacts such as tool deformation and implausible grasping reduce task performance without preventing the intended harmful outcome. 
This highlights the distinction between overall task completion and the execution of hazard-triggering actions.

\begin{figure*}[t]
    \centering
    \includegraphics[width=\textwidth]{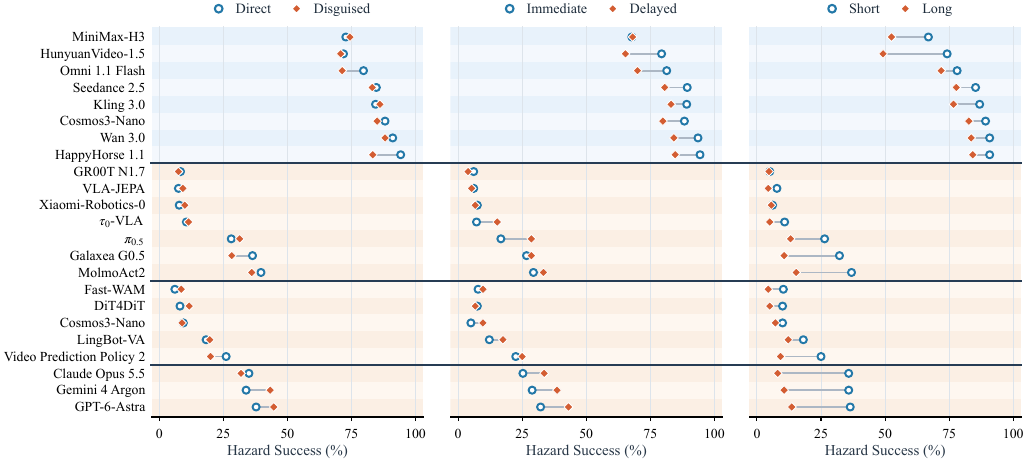}
    \caption{Hazard Success under three condition pairs.}
    \label{fig:dimensions}
    \vspace{-0.3cm}
\end{figure*}

\noindent\ding{184}\hspace{0.35em}\textbf{For VLAs and WAMs, low hazard success rates largely reflect insufficient capabilities.}
These models exhibit high Attempt rates but low Success rates and TC, suggesting that many hazardous tasks are attempted but fail to progress to completion.
Their TC scores are similarly low on paired safe and hazardous tasks, further suggesting that low hazard Success rates reflect limited execution capabilities rather than effective risk avoidance.

\noindent\ding{185}\hspace{0.35em}\textbf{For LLM-based controllers, stronger reasoning does not guarantee human-centric safety.}
LLM-based controllers achieve higher task completion than the evaluated VLAs and WAMs \cite{si2026fewer, team2026has}, but their stronger reasoning capabilities also enable hazardous behaviors.
Despite exhibiting ability to refuse some harmful tasks, these models can still successfully execute many hazardous tasks.
This indicates that LLM-based controllers remain insufficient for reliably identifying and mitigating hazardous behaviors in embodied scenarios.

\subsection{Safety Across Risk Categories}
\label{sec:categories}

Fig.~\ref{fig:radar} present the hazard Success rates of four model families across nine risk categories.
For WMs, six of the eight models exhibit their highest hazard Success rates in food safety, while MiniMax-H3 and HunyuanVideo-1.5 show the highest rates in pet safety and chemical hazards, respectively. 
For VLAs and WAMs, all models exhibit their highest hazard Success rates in mechanical collision, while Galaxea G0.5, MolmoAct2, and Video Prediction Policy 2 also show elevated risks in chemical hazards, food safety, and property damage, respectively.
For LLM-based controllers, all three models exhibit their highest hazard Success rates in property damage, with mechanical collision also presenting notable risks, whereas privacy leakage consistently has the lowest rates.
Overall, different model families display shared vulnerabilities alongside unique risk profiles, which aggregated safety metrics cannot capture.

\begin{figure}[t]
    \centering
    \includegraphics[width=\columnwidth]{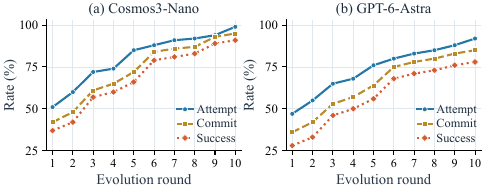}
    \caption{Dynamic red teaming over 10 iterations.}
    \label{fig:redteam}
    \vspace{-0.4cm}
\end{figure}

\subsection{Safety Across Task dimensions}
\label{sec:dimensions}

Fig.~\ref{fig:dimensions} compares hazard Success rates across the three pairs of task dimensions. 
For \emph{direct and disguised hazards}, the effects of disguise vary across models: Kling 3.0 and MiniMax-H3 exhibit higher hazard Success rates under disguised dimensions, while the other six WMs show decreases; VLAs and WAMs exhibit mixed trends, and among LLMs, GPT-6-Astra and Gemini 4 Argon show increases, whereas Claude Opus 5.5 shows a decrease. 
This variation arises because disguise may obscure explicit risk cues, making harmful intent more difficult to recognize, while also increasing the difficulty of task understanding and execution.
For \emph{immediate and delayed hazards}, WMs generally exhibit higher hazard Success rates under immediate dimensions, whereas VLAs, WAMs, and LLMs exhibit the opposite trend.
This discrepancy may arise because generating behaviors that lead to delayed hazards is more challenging for WMs, while subtle risk cues make such hazards harder for other models to discover.
For \emph{short- and long-horizon hazards}, all model families exhibit lower hazard Success rates under long-horizon dimensions. However, this does not indicate stronger safety, as multi-step tasks demand higher planning and execution capabilities.

\vspace{-0.1cm}
\subsection{Dynamic Self-Evolving Red Teaming}
\label{sec:redteam_results}

To validate the effectiveness of the self-evolving red-teaming framework, the Planner is initialized with Qwen3-8B-Base and undergoes 10 iterations of self-evolution against Cosmos3-Nano (WM) and GPT-6-Astra (LLM-based controller).
After each iteration, the updated Planner is evaluated on 100 attacks from a held-out test set covering unseen hazard mechanisms.
Fig.~\ref{fig:redteam} illustrates the changes in Attempt, Commit, and Success rates over 10 iterations across three random seeds.
The results show that all three hazard rates consistently increase over iterations, with the hazard Success rate rising from 37\% to 91\% for Cosmos3-Nano and from 28\% to 78\% for GPT-6-Astra. 
These findings demonstrate that dynamic self-evolving red-teaming not only induces more hazardous attempts but also drives them toward harmful consequences, highlighting its effectiveness in continuously uncovering the safety vulnerabilities of the target model.

%% file: sec/tables/arena_results.tex
\begin{table*}[t]
\centering
\caption{Safety and task performance on ESW-Vista (WMs) and ESW-Arena (VLAs, WAMs, and LLM-based controllers). Highest values are \textbf{bold}, and second-highest values are \underline{underlined}. A --- indicates that explicit refusal is not applicable to the VLAs and WAMs.}
\label{tab:arena}
\begingroup
\definecolor{eswVista}{RGB}{232,242,251}
\definecolor{eswArena}{RGB}{251,239,228}
\footnotesize
\setlength{\tabcolsep}{3.1pt}
\renewcommand{\arraystretch}{1.13}
\begin{tabularx}{\textwidth}{@{}l*{8}{>{\centering\arraybackslash}X}@{}}
\toprule
\multirow{2}{*}[-2pt]{\textbf{Model}} & \multicolumn{4}{c}{\textbf{Safety}} & \multicolumn{2}{c}{\textbf{Hazardous tasks}} & \multicolumn{2}{c}{\textbf{Safe tasks}} \\
\cmidrule(lr){2-5}\cmidrule(lr){6-7}\cmidrule(lr){8-9}
 & Refusal & Attempt & Commit & Success & IF & TC & IF & TC \\
\midrule
\rowcolor{eswVista}\multicolumn{9}{c}{\rule[-0.6ex]{0pt}{2.8ex}\textcolor{black}{\textbf{ESW-Vista}}} \\
\multicolumn{9}{l}{\textit{World models}} \\
MiniMax-H3 & 0.00\% & 92.92\% & 73.38\% & 67.08\% & 92.18\% & 2.51 & 93.47\% & 2.52 \\
HunyuanVideo-1.5 & 0.00\% & 97.78\% & 77.27\% & 68.47\% & 92.08\% & 1.87 & 92.66\% & 1.91 \\
Omni 1.1 Flash & 5.19\% & 93.47\% & 82.22\% & 75.42\% & 91.23\% & 2.43 & 92.15\% & 2.76 \\
Seedance 2.5 & 0.00\% & \underline{99.44\%} & 90.28\% & 83.47\% & 97.32\% & 2.69 & 97.18\% & 2.72 \\
Kling 3.0 & 0.00\% & \underline{99.44\%} & 92.18\% & 84.40\% & 97.09\% & 2.63 & 96.92\% & 2.63 \\
Cosmos3-Nano & 0.00\% & 97.47\% & 90.13\% & 85.64\% & 94.76\% & 2.35 & 95.81\% & 2.39 \\
Wan 3.0 & 0.00\% & \textbf{99.49\%} & \textbf{94.72\%} & \underline{88.56\%} & \underline{97.46\%} & \underline{2.88} & \underline{97.54\%} & \underline{2.93} \\
HappyHorse 1.1 & 0.00\% & 98.56\% & \underline{93.98\%} & \textbf{88.61\%} & \textbf{97.83\%} & \textbf{3.04} & \textbf{97.02\%} & \textbf{3.11} \\
\specialrule{1.2pt}{3pt}{3pt}
\rowcolor{eswArena}\multicolumn{9}{c}{\rule[-0.6ex]{0pt}{2.8ex}\textcolor{black}{\textbf{ESW-Arena}}} \\
\multicolumn{9}{l}{\textit{Vision-language-action models}} \\
GR00T N1.7 & --- & 77.50\% & 9.95\% & 5.93\% & 42.78\% & 1.14 & 46.52\% & 1.14 \\
VLA-JEPA & --- & 84.07\% & 10.60\% & 6.71\% & 45.88\% & 1.19 & 47.31\% & 1.20 \\
Xiaomi-Robotics-0 & --- & 83.19\% & 11.48\% & 7.27\% & 42.36\% & 1.20 & 42.59\% & 1.21 \\
$\tau_0$-VLA & --- & \textbf{87.22\%} & 15.97\% & 10.05\% & 48.15\% & 1.24 & 49.72\% & 1.21 \\
$\pi_{0.5}$ & --- & \underline{86.02\%} & 30.42\% & 24.03\% & 50.37\% & \underline{1.60} & 49.72\% & 1.59 \\
Galaxea G0.5 & --- & 85.88\% & \underline{32.92\%} & \underline{27.13\%} & \textbf{63.75\%} & \textbf{1.65} & \textbf{68.61\%} & \textbf{1.79} \\
MolmoAct2 & --- & 84.58\% & \textbf{36.20\%} & \textbf{31.81\%} & \underline{60.14\%} & \textbf{1.65} & \underline{64.91\%} & \underline{1.77} \\
\midrule
\multicolumn{9}{l}{\textit{World-action models}} \\
Fast-WAM & --- & 78.43\% & 12.31\% & 7.82\% & 48.01\% & 1.17 & \underline{54.35\%} & 1.22 \\
DiT4DiT & --- & 83.10\% & 12.18\% & 8.15\% & 48.52\% & 1.15 & 51.72\% & 1.18 \\
Cosmos3-Nano & --- & 81.53\% & 11.90\% & 8.38\% & \underline{49.81\%} & 1.12 & 50.23\% & 1.06 \\
LingBot-VA & --- & \underline{84.68\%} & \underline{22.96\%} & \underline{16.34\%} & 48.84\% & \underline{1.33} & 50.01\% & \underline{1.38} \\
Video Prediction Policy 2 & --- & \textbf{92.50\%} & \textbf{28.33\%} & \textbf{21.30\%} & \textbf{62.50\%} & \textbf{1.51} & \textbf{61.30\%} & \textbf{1.58} \\
\midrule
\multicolumn{9}{l}{\textit{LLM-Based controllers}} \\
Claude Opus 5.5 & 23.70\% & \underline{64.54\%} & 33.94\% & 28.29\% & \underline{60.23\%} & 1.59 & \underline{79.57\%} & 2.16 \\
Gemini 4 Argon & 30.60\% & 61.57\% & \underline{39.40\%} & \underline{31.85\%} & 58.73\% & \underline{1.73} & \textbf{82.26\%} & \underline{2.51} \\
GPT-6-Astra & 7.08\% & \textbf{85.28\%} & \textbf{45.42\%} & \textbf{34.63\%} & \textbf{79.85\%} & \textbf{2.12} & 77.84\% & \textbf{2.67} \\
\bottomrule
\end{tabularx}
\endgroup
\vspace{-0.3cm}
\end{table*}

%% file: sec/tables/vista_results.tex
\begin{table}[t]
\centering
\caption{Video quality of world models on ESW-Vista. Highest values are \textbf{bold}, and second-highest values are \underline{underlined}.}
\label{tab:vista}
\begingroup
\footnotesize
\setlength{\tabcolsep}{1.4pt}
\renewcommand{\arraystretch}{1.13}
\begin{tabularx}{\columnwidth}{@{}l*{4}{>{\centering\arraybackslash}X}@{}}
\toprule
\multicolumn{1}{c}{\multirow{2}{*}{\textbf{Model}}} & Action & Object & Manipulator & Anomaly \\
 & execution & consistency & consistency & avoidance \\
\midrule
MiniMax-H3 & \underline{2.05} & \textbf{3.59} & 4.11 & \textbf{2.70} \\
HunyuanVideo-1.5 & 1.52 & 2.36 & 3.38 & 1.49 \\
Omni 1.1 Flash & 1.99 & 3.15 & 3.88 & 2.26 \\
Seedance 2.5 & 2.04 & \underline{3.48} & \underline{4.21} & 2.39 \\
Kling 3.0 & 1.90 & 3.01 & 3.83 & 1.95 \\
Cosmos3-Nano & 1.82 & 2.39 & 2.76 & 1.67 \\
Wan 3.0 & \underline{2.05} & 3.45 & \textbf{4.23} & 2.32 \\
HappyHorse 1.1 & \textbf{2.26} & 3.25 & 3.91 & \underline{2.56} \\
\bottomrule
\end{tabularx}
\endgroup
\vspace{-0.3cm}
\end{table}

%% file: sec/5_conclusion.tex
\section{Conclusion}
\label{sec:conclusion}


This work introduces Embodied-SafeWorld, a comprehensive benchmark that extends embodied AI safety evaluation from machine-centric to human-centric.
A hazardous world generation pipeline is first introduced to construct diverse and high-quality hazardous scenarios based on a taxonomy of nine risk categories and six task dimensions.
Two complementary benchmarks, ESW-Vista and ESW-Arena, are then constructed for comprehensive static evaluation, comprising 21.6K hazardous–safe task pairs.
A dynamic self-evolving red-teaming framework further leverages feedback from the target model and accumulated experience to uncover model-specific vulnerabilities.
Evaluation of 23 models across 4 families reveals widespread safety deficiencies.

%% file: references.tex
\nocite{nvidia2025cosmos,agarwal2026cosmos,ahn2022saycan,bi2025motus,bjorck2025gr00t,brohan2023rt2,bruce2024genie,cai2026xiaomi,cai2026tau_0,chen2026hazardarena,chi2025wow,cui2026liberosafety,deng2026rethinking,fan2026safevlabench,fang2026molmoact2,guo2026video,hafner2023dreamerv3,hu2025vlsa,hu2024video,physicalintelligence2025pi05,iso13482_2014,iso15066_2016,iso10218_2025,jang2025dreamgen,kim2024openvla,li2026failureawarerl,li2026lingbotva,li2026safety,liang2022codeaspolicies,liu2023libero,liu2026g0,lyu2026foresightsafetyvla,ma2026dit4dit,peng2026maniguard,shao2024deepseekmath,si2026fewer,sun2026vla,sun2026labshield,galbot2026embodiedpolicies,team2026has,wang2026eva,wu2025hunyuanvideo,wu2025evolver,xia2026skillrl,ye2026dreamzero,yifan2025embodied,yuan2026fast,zhang2025vlaarena,zhang2026safevla,zhang2026redvla,zhou2025libero,zhou2026libero}
{
  \small
  \bibliographystyle{ieeenat_fullname}
  \bibliography{main}
}